\documentclass[conference]{IEEEtran}
\IEEEoverridecommandlockouts
\usepackage[T1]{fontenc}   %
\usepackage[table]{xcolor}
\usepackage{graphicx,booktabs,amsmath,amssymb,siunitx,url,etoolbox}
\usepackage[hidelinks,hypertexnames=false]{hyperref}   %
\usepackage{algorithm}
\usepackage[noend]{algpseudocode}
\usepackage[capitalise]{cleveref}

\newcommand{\ours}{\textsc{Prefetch-ReGround}}
\newcommand{\prdl}{PR-deadline}
\newcommand{\prdur}{PR-duration}
\newcommand{\prsel}{PR-selected}

\definecolor{prteal}{HTML}{00897B}\definecolor{prtealbg}{HTML}{E3F3F1}
\definecolor{plan}{HTML}{C8761A}\definecolor{planbg}{HTML}{FBEFE2}
\definecolor{groupbg}{HTML}{F1F1F1}\definecolor{baseink}{HTML}{6E6E6E}
\newcommand{\tabstyle}{\setlength{\aboverulesep}{0pt}\setlength{\belowrulesep}{0pt}\setlength{\extrarowheight}{0.35ex}}   %
\AtBeginEnvironment{table}{\tabstyle}\AtBeginEnvironment{table*}{\tabstyle}
\newcommand{\oursrow}{\rowcolor{prtealbg}}
\newcommand{\oursname}{\textbf{\textcolor{prteal}{\prdl{}}}}
\newcommand{\grouprow}[2]{\rowcolor{groupbg}\multicolumn{#1}{l}{\emph{#2}}}
\newcommand{\latrow}[2]{\rowcolor{planbg}\multicolumn{#1}{l}{\textcolor{plan}{\textbf{#2}}}}
\newcommand{\lat}[1]{\textcolor{plan}{#1}}

\title{Don't Wait for the Brain: Latency-Aware Plan Prefetching and Re-grounding for Hierarchical VLA Agents}
\author{{\fontsize{10.5}{12}\selectfont Junyan Liu$^{a}$, Cheng Peng$^{b,*}$, Song Hu$^{c}$, Kun Zou$^{b}$, Peijie Huang$^{a}$, Bowen Zhang$^{d}$, Xiaojiang Peng$^{e}$, Ah Chung Tsoi$^{f}$}%
\thanks{This work was supported by the Fund for Major Science and Technology Special Project of Zhongshan (2025A1017).}%
\thanks{$^{*}$Corresponding author: Cheng Peng (e-mail: pengcheng@zsc.edu.cn).}%
\thanks{$^{a}$College of Mathematics and Informatics, South China Agricultural University, Guangzhou, 510642, Guangdong, China.}%
\thanks{$^{b}$School of Computing, University of Electronic Science and Technology of China, Zhongshan Institute, Zhongshan,
528402, Guangdong, China.}%
\thanks{$^{c}$School of Electrical Engineering and Automation, Suzhou University of Technology, Suzhou, 215500, Jiangsu, China.}%
\thanks{$^{d}$College of Big Data and Internet and $^{e}$School of Artificial Intelligence, Shenzhen Technology University, Shenzhen,
518118, Guangdong, China.}%
\thanks{$^{f}$School of Computing and Information Technology, University of Wollongong, Wollongong, NSW 2522, Australia.}}

\begin{document}
\maketitle
\begin{abstract}
Hierarchical robot agents pair a slow vision-language planner with a fast vision-language-action (VLA) policy. If the robot
waits for each plan, planner latency multiplies completion time; if it plans ahead, cached plans carry stale coordinates and
lookahead the planner does not yet know. We present a scheduler that needs no retraining of planner or VLA and requests plans before they are needed,
chooses how far ahead to plan from the planner's lookahead accuracy, the remaining time and the latency, and re-grounds cached
subgoals on the current image at adoption. A strong alternative is to select a fixed rule for each deployment condition on
validation. In closed-loop simulation on a manipulation benchmark with injected latency, our scheduler matches such a selector with real planners
without the per-condition search (the selector is up to 6 points better with a synthetic planner); when latency or deadline
change after selection, the frozen selected rule falls behind in 15 of 18 transfers, by up to 38 points after a latency
change and 12 after a deadline change, while the scheduler adapts at run time. With learned planner, grounder and completion detector and measured computation, the gain persists for a
17.6\,s reasoning planner (on-time success 2.9\% to 9.7\%); no statistically significant improvement was observed with
the 1.4\,s local planner. Absolute success with fully learned components remains low.
\end{abstract}

\section{Introduction}
\label{sec:intro}
\begin{figure*}[t]
\centering
\includegraphics[width=\textwidth]{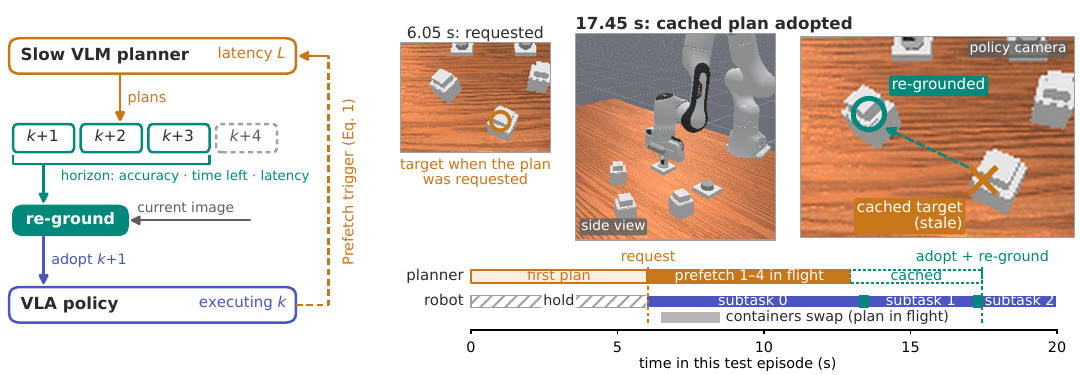}
\caption{Left: information flow of \prdl{} (schematic). Plans returned by the slow planner are cached; the teal bracket marks
the prefetched prefix, whose length is chosen from lookahead accuracy, time left and latency (dashed: not yet requested). The
next cached subgoal is re-grounded on the current image when adopted. The prefetch trigger (\cref{eq:fire}) fires once the
current subtask could end before a request issued now returns, which for long latencies can be at the start of a subtask. Right: test episode 5 of
ButtonUnmaskSwap at $L = 6$\,s, replayed step-identically. One request at 6.05\,s prefetches subgoals 1--4; the containers
swap while it is in flight; when subgoal 2 is adopted at 17.45\,s its stored target ($\times$) is the wrong container and
re-grounding on the current image ($\circ$) finds the right one. The policy-camera views show the cached and refreshed target coordinates;
the side view provides scene context.}
\label{fig:teaser}
\end{figure*}

Hierarchical vision-language-action (VLA) agents split long-horizon manipulation between a planner that turns an instruction
and an image into a language subgoal and a policy that executes it at control rate~\cite{hirobot2025,pi05,gr00tn1,dai2026robomme}.
Planner latency can arise from reasoning, remote serving, or resource contention; remote reasoning planners take tens of
seconds per call~\cite{astra2026}, and faster planners help~\cite{fastplans2026}. Even models that put reasoning and actions
in one token stream are built to hide reasoning latency behind execution~\cite{ora2026}. We study runtime scheduling for hierarchical VLA
agents with fixed planner and controller interfaces, using controlled simulation to isolate latency effects; planner
selection remains a separate trade-off.

Yet hierarchical agents are evaluated as if the planner answered instantly. Injecting realistic latency into the
memory-intensive RoboMME benchmark~\cite{dai2026robomme} exposes two costs. If the robot holds while waiting, it pays a
\emph{time tax}: $1.9\times$ the steps at 3\,s and $5.9\times$ at 20\,s. If it keeps executing its finished subgoal, it pays an
\emph{error tax}: success drops from 92\% to 60\% at 3\,s. The official protocol, querying at every action chunk, falls
from 88\% to 33\% success within the step budget at 3\,s.

The fix is \emph{scheduling}. \ours{} is a training-free layer that decides \emph{when}
to request a plan (from subtask-duration statistics), \emph{how far} to plan (only as far as the planner knows now at least as
well as it would later, unless waiting would miss the deployment's deadline), and \emph{what to do} with a plan that arrives early: its coordinates describe the scene at request time, so
\ours{} keeps the cached text and \emph{re-grounds} it on the current image at adoption (\cref{fig:teaser}). With oracle plan
content, our scheduler (\prdl{}) raises success within the 1300-step budget (65\,s) from 74\% to 90\% at 6\,s and from 20\% to
81\% at 20\,s on the same scenarios, without lowering success within 4000 steps.

We then replace the oracles one at a time. A real planner is reliable early, when the subgoal sequence follows from the
instruction, and unreliable in mid-episode lookahead, so no fixed horizon is right everywhere (worst gaps 17--44 points);
weighing what the planner knows now against asking later and against the deadline keeps the largest observed gap to 6. A rule selected per condition on
validation does as well with real planners, and better with a synthetic one, but the selected rule must be reconsidered when
deployment conditions change; changing only the deadline allows re-scoring existing validation logs. Frozen and carried to
another condition, it falls behind our scheduler in 15 of 18 transfers, by up to 38 points. The gain grows with latency; no
statistically significant improvement was observed with the 1.4\,s local planner.

\textbf{Contributions.} (i) \emph{Failure mechanisms:} we separate the cost of waiting for the planner, the errors of
continuing a finished subgoal and the stale coordinates of plans requested early, with paired controls; a hold-matched control
shows that, where cached plans are stale, refreshed coordinates rather than the pause remove the success loss of planning
ahead. (ii) \emph{Scheduler:} a training-free layer that combines request timing, a deadline-aware horizon weighing the
planner's lookahead accuracy against asking later and against the remaining time, and re-grounding at adoption. (iii)
\emph{Evidence and boundaries:} paired comparisons on 350 test scenarios against fixed horizons and a validation-selected rule,
under condition transfer, with learned components and measured costs, establishing where it helps,
where it does not, and what it saves.

\section{Related Work}
\label{sec:related}
\textbf{Hiding the latency of the action policy.} RTC~\cite{black2025rtc} inpaints overlapping action chunks so that a VLA's
own inference (about 0.1\,s per chunk) does not stall execution, and FASTER~\cite{faster2026} speeds up flow-based VLAs. These
methods address the fast loop; we keep the VLA fixed and schedule the slow planner above it.

\textbf{Coordinating a slow planner with a fast executor.} Hierarchical agents pair a reasoning model with a fast
controller~\cite{hirobot2025,pi05,gr00tn1}; recent work studies their design space~\cite{whatmatters2026} or makes the planner
faster~\cite{fastplans2026}. ARP~\cite{dey2026arp} trains the policy to tolerate a slow VLM memory, Slow
Brain~\cite{slowbrain2026} fuses a 1--3\,s VLM choice into a fast planner, and Astra~\cite{astra2026} waits for an API
planner of 20\,s or more and keeps its plan until a learned monitor reports completion; a follow-up harness sets review
budgets from subtask-duration priors~\cite{astraharness2026}, and Spotter~\cite{spotter2026} lets the policy lead and calls
the VLM only on confirmed errors. We instead decide, without training,
when to ask, how far ahead to plan and what to do with an early answer, and compare such a monitor and VLM success
detectors~\cite{du2023success} with a proprioceptive detector inside the loop. Unified models~\cite{pi1,ora2026} move
planning into the policy, yet $\pi_1$ still runs task-level reasoning asynchronously about every 1--2\,s and Ora decides
itself when to think; this moves the slow-fast boundary rather than removing it.
We schedule the case where the planner is external and frozen.

\textbf{Using cached plans after the state has changed.} IdleSpec~\cite{idlespec2026} drafts LLM tool calls speculatively and
merges them on arrival. Speculative decoding~\cite{leviathan2023speculative} computes ahead and checks before use; we borrow
only this pattern: re-grounding refreshes a cached plan's coordinates on the current image, but unlike speculative
verification it does not guarantee the output a reactive request would have produced, and it cannot repair wrong text. Published systems enter our experiments only through their scheduling protocols and
released components (\cref{tab:sched}); the other methods above are compared conceptually.

\section{Problem Setup}
\label{sec:setup}

\textbf{Agent and benchmark.} A planner maps the instruction and the current image to a grounded subgoal (e.g.\ \emph{``pick
up the green cube at $\langle 64, 89\rangle$''}); a frozen $\pi_{0.5}$-based VLA, the grounded-subgoal variant of
MME-VLA~\cite{dai2026robomme}, executes it in 16-action chunks at 20\,Hz, and a new subgoal is needed whenever a subtask
completes. We use seven RoboMME tasks~\cite{dai2026robomme} covering counting (PickXtimes, SwingXtimes), container tracking
(ButtonUnmaskSwap, VideoUnmaskSwap), sequencing (BinFill) and trajectory replay (PatternLock, RouteStick). All reported numbers
use the official test split (50 episodes per task); everything we tune is tuned on the validation split. Episodes are capped
at 4000 steps (200\,s); we report success within the cap (\emph{success@4000}) and within 1300 steps (65\,s;
\emph{success@1300}), the budget of the official evaluation and of Astra-on-RoboMME~\cite{astra2026}. Latencies and deadlines are given in
seconds and durations in control steps at 20\,Hz.

\textbf{Planner latency.} A request issued at step $t$ is answered from the observation at $t$ and delivered $L$ seconds later, at
step $t+\mathrm{round}(20L)$ (20\,Hz);
planning $m$ subgoals in one call adds $0.3(m{-}1)$\,s. We sweep $L\in\{0.3, 1, 3, 6, 20\}$\,s. The low end matches local
planners on one A800 (Qwen3-VL-4B/8B: 0.26/0.38\,s per subgoal), the high end remote reasoning models~\cite{astra2026}. While
the robot holds, the simulation keeps stepping, so waiting costs simulated time and the scene can change.
Only planner latency and a fixed re-grounding hold are billed (not VLA inference, as in the benchmark; the Astra monitor
pauses the simulation, as in its protocol), which isolates scheduling; \cref{sec:exp-ledger} charges all computation.

\textbf{Oracles.} To isolate scheduling, the main experiments use three oracles: the ground-truth subgoal \emph{text}, its
\emph{coordinates} from the simulator, computed on the observation at request time (so a cached plan can be stale), and the
completion \emph{timing}. \Cref{sec:exp-real} replaces them one at a time with a zero-shot 8B planner, an 8B grounder and a
learned or visual completion detector, and finally all at once.

\textbf{Synthetic planner.} To control lookahead accuracy, a synthetic planner takes the oracle subgoal sequence and, per
episode and subtask, draws one uniform $u$: the subgoal is written correctly at lookahead depth $d$ iff $u < \gamma^d$ (asked at
the subtask itself, $d = 0$, it is always right). Errors are thus nested across depths (wrong at depth $d$ implies wrong deeper)
and independent across subtasks; a wrong subgoal is another of the task's subgoal templates drawn uniformly, grounded by the
simulator on the current image like a real planner's text (text only if the named object is absent). We do not vary the error type.

\textbf{Paired evaluation.} The test split has 350 scenarios (7 tasks $\times$ 50 episodes). Every comparison is paired
on scenario, VLA seed and GPU type; with deterministic kernels, re-running an episode reproduces it step by step (300/300),
so paired differences isolate the scheduler. We report means with 95\% bootstrap intervals that resample scenarios, keeping a
scenario's seeds together. VLA seeds per experiment group: three for the oracle-content latency sweeps (\cref{fig:results}a) and their detector counterparts in \cref{fig:oracle}; two for the 8B planner with oracle timing (\cref{tab:real,tab:gap}) and for the 8B rows of \cref{fig:oracle}; one for the
remaining experiments unless otherwise specified in the figure or table captions. In total we ran over \num{65000} rollouts;
Appendix~\ref{app:seeds} lists seeds and sample sizes per result, and Appendices~\ref{app:switches}--\ref{app:hardware} give run
switches, parameters, hardware and determinism checks. A method's \emph{recovered} share of the
latency-induced completion-time overhead is the per-episode $(s_\text{reactive}-s_\text{method})/(s_\text{reactive}-s_0)$ in
steps to success ($s_0$: zero latency), computed on episodes that succeed in all three runs with $s_\text{reactive} > s_0$ and
summarized by its median.

\section{Method}
\label{sec:method}

The scheduler sits between planner and VLA and treats both as black boxes; the scheduling layer itself needs no training,
and neither planner nor VLA is retrained (its tables are estimated from rollouts; the optional completion detector below is
trained separately). The baseline \emph{reactive}
scheduler requests the next subgoal when the current subtask completes and holds the robot until it arrives, paying $L$ at every boundary (\cref{fig:teaser}). \Cref{alg:sched} gives one control step of our scheduler.

\begin{algorithm}[t]
\caption{\prdl{} (\ours{} with the horizon of \cref{eq:know}), executed at every control step $t$}
\label{alg:sched}
\small
\begin{algorithmic}[1]
\Require duration table $q$ (steps); accuracy tables $a$, $a_{\mathrm{now}}$; deadline $B$; latency $L$, extra-subgoal cost $\delta$ (s) and $L_{\mathrm{step}}$; active plan $\pi$ for subtask $k$ (elapsed $e_t$ steps); cache $C$
\If{subtask $k$ completed \Comment{oracle, detector or monitor}}
  \State $k \gets k{+}1$
  \If{$k \in C$} \State $\pi \gets \textsc{ReGround}(C.\mathrm{pop}(k), o_t)$ \Comment{hold 0.3\,s}
  \Else \State request $k$ unless pending; hold \Comment{reactive}
  \EndIf
\EndIf
\If{none pending $\wedge$ $k{+}1 \notin C$ $\wedge$ $q_{10}(d_k) - e_t \le L_{\mathrm{step}}$}
  \State $m \gets H(k, t)$ \Comment{\cref{eq:know}; all if $a \equiv 1$}
  \State \textbf{if} $m > 0$: request $k{+}1,\dots,k{+}m$ from $o_t$ \Comment{after $L{+}(m{-}1)\delta$\,s}
\EndIf
\State on delivery: future plans $\to C$; a current-subtask plan is adopted at once
\State execute the VLA chunk for $\pi$ unless holding
\end{algorithmic}
\end{algorithm}

\textbf{When to request.} From zero-latency training rollouts (100 episodes per task) we tabulate quantiles of each task's
subtask durations $d_k$. While subtask $k$ runs, with elapsed time $e_t$ at step $t$, the next plan is requested at
\begin{equation}
  t^{\mathrm{req}}_{k+1} = \min\bigl\{\, t \;:\; q_{10}(d_k) - e_t \le L_{\mathrm{step}} \,\bigr\},
  \label{eq:fire}
\end{equation}
where $d_k$ and $e_t$ are in control steps and $L_{\mathrm{step}} = \mathrm{round}(20L)$ converts the latency $L$ (s) at 20\,Hz
(likewise $\delta_{\mathrm{step}} = \mathrm{round}(20\delta)$), i.e.\ as soon as the subtask could plausibly end before a request issued now returns; an early request only costs a plan
waiting in a cache, a late one costs idle time.

\textbf{How far ahead: what the planner knows now, against what waiting costs.} Subtasks last 17--63 steps (1--3\,s), so for
larger $L$ a single prefetched plan still arrives late, and the scheduler requests $m$ subgoals in one call, returned after
$L + (m{-}1)\delta$\,s ($\delta{=}0.3$). With a real planner, reliability rather than coverage binds. The planner receives the
task's benchmark prompt, the instruction, the names of the subgoals adopted so far, 8 frames of the episode and the current
image; a reactive request asks for the subgoal to execute now, a prefetch request names the subgoal being executed (or the last
one queued) and asks for the $m$ after it. Neither states the subtask index or the number of completed repetitions. On the
four tasks with requests in subtask 0, the 8B planner writes the next subgoal correctly in all 1600 such requests, since the sequence
follows from the instruction; from subtask 2 on, its lookahead must infer progress from this input and is right in 1--60\%
(\cref{fig:horizon}), while asking at the subtask itself is right in 98--100\% for counting tasks but 15--18\% for trajectory
replay. We estimate on validation runs $a(k, j)$, the accuracy of the $j$-th lookahead subgoal requested during subtask $k$, and
$a_{\mathrm{now}}(k')$, the accuracy of asking at subtask $k'$. Both tables are
stored for three stages, $k = 0$, $1$ and ${\ge}2$; the scheduler looks up the stage of the \emph{believed} subtask index
(oracle or detector), which also indexes the cache. Given a deployment deadline $B$ (in steps, $B = 20\times$ the deadline
in seconds) and $K$, the task's median number of subtasks in training, the scheduler plans
\begin{equation}
\begin{aligned}
  H(k, t) &= \max\bigl\{J \ge 0 : a(k, j) \ge b_{k+j}\ \forall j \le J\bigr\},\\
  b_{k'} &= \begin{cases} a_{\mathrm{now}}(k') & \text{if } P_{\mathrm{on}} \ge \tfrac12,\\ \min\bigl(\tfrac12, a_{\mathrm{now}}(k')\bigr) & \text{otherwise,}\end{cases}\\
  P_{\mathrm{on}}(k, t) &= \Phi\Bigl(\frac{B - t - \hat T_k}{\sigma_k}\Bigr),
\end{aligned}
  \label{eq:know}
\end{equation}
at most all remaining subtasks. $P_{\mathrm{on}}$ estimates whether the reactive scheduler would finish in time: $\Phi$ is
the standard normal CDF, $\hat T_k = \mu_k + (K{-}1{-}k)\,L_{\mathrm{step}}$ is the reactive scheduler's expected remaining
time, $\mu_k$ sums the median remaining duration of subtask $k$ and the medians of subtasks $k{+}1..K{-}1$, and $\sigma_k^2$
sums their $((q_{90}{-}q_{10})/2.56)^2$. The horizon is 0 (no prefetch, the next plan is requested reactively) when no prefix qualifies.
If waiting fits the deadline, it plans only what it knows as well as it would later; otherwise
it plans every subgoal that is more likely right than wrong, or, where asking later is itself right less than half the time,
at least as likely right as asking later. Both $\tfrac12$s are fixed, not tuned. With oracle text
$a \equiv a_{\mathrm{now}} \equiv 1$ and the scheduler plans all remaining subgoals at once, the same decisions as planning
everything; at 6\,s (both run) outcomes agree on all 350 test episodes.

\begin{figure}[t]
\centering
\includegraphics[width=\columnwidth]{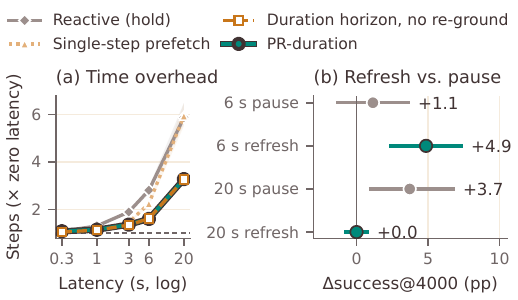}
\caption{Mechanisms with oracle plan content (\prdur{}). (a) Steps to success relative to zero latency, median over episodes
that succeed in both, 95\% bands; \prdur{} recovers 62\% (6\,s) and 44\% (20\,s) of the latency-induced overhead. (b)
Hold-matched control: paired change in success@4000 from pausing 0.3\,s without refreshing (vs.\ no re-grounding) and from
refreshing during that pause (vs.\ pause only).}
\label{fig:results}
\end{figure}

\textbf{Variants.} \ours{} (PR) variants share request timing and re-grounding and differ in how far they plan.
\textbf{\prdl{}} is the scheduler of this paper (\cref{eq:know}). \textbf{\prdur{}} plans
the subtasks expected to start before a following request could return (the smallest $m$ with
$\hat t_{m+1} \ge 2L_{\mathrm{step}} + m\,\delta_{\mathrm{step}}$, $\hat t$ from median durations); it is the variant of the
oracle-text sweeps (\cref{fig:results,fig:oracle}). \textbf{\prsel{}} chooses per latency, on validation and
by a rule fixed before testing (maximize success@4000, then success@1300), among reactive, single-step prefetching and
\prdur{}. Both serve as mechanism analyses, not as evidence for \prdl{}. We also compare an absolute cap, $a(k, j) \ge \tau = 0.85$, which ignores the cost of waiting and the accuracy of asking later.

\textbf{What to do with an early plan: re-ground at adoption.} A cached plan's coordinates point to where an object \emph{was}
at request time, which is wrong once containers are swapped or objects moved. \ours{} keeps the cached subgoal \emph{text} and
recomputes its coordinates on the current image when adopting it, holding for 0.3\,s, the measured cost of a 4B grounding model.
Re-grounding is cheap because it does not plan; it only localizes a named object.

\textbf{Removing the timing oracle: completion detection.} A gradient-boosted classifier predicts from proprioception alone
whether the active subtask has completed. Zero-latency rollouts leak the label, because the VLA switches subgoal at the exact
completion step, so we train on \emph{delayed-switch} traces in which the old subgoal keeps running after completion
(details: Appendix~\ref{app:detector}). Plans and cache are indexed by the \emph{believed} subtask: an
early fire adopts the next plan too soon and advances the index without re-synchronization; a duration watchdog catches
missed completions.

\section{Experiments}
\label{sec:exp}

\begin{table}[t]
\centering
\caption{Oracle plan content, 1 seed: success@4000 / success@1300 (\%) on the 350 test scenarios, grouped by completion
signal. Zero latency: 90 / 89 (detector: 83 / 83). $\dagger$: plan-all run; under oracle text \cref{eq:know} makes the same
decisions (350/350 identical outcomes at 6\,s, where both were run).}
\label{tab:sched}
\footnotesize
\setlength{\tabcolsep}{3pt}
\begin{tabular}{lccc}
\toprule
Scheduler & \lat{3\,s} & \lat{6\,s} & \lat{20\,s} \\
\midrule
\grouprow{4}{Re-implemented protocols} \\
Official RoboMME~\cite{dai2026robomme} & 85 / 33 & 67 / 23 & 23 / \phantom{0}2 \\
Async loop (no hold)           & 54 / 48 & 46 / 35 & 29 / 13 \\
Astra-style~\cite{astra2026}   & 86 / 81 & 87 / 68 & 73 / 19 \\
\prdur{} (Astra monitor)       & 87 / 87 & 86 / 85 & 83 / 68 \\
\midrule
\grouprow{4}{Oracle completion timing} \\
Continue old subgoal           & 60 / 58 & 51 / 43 & 33 / 16 \\
Reactive (hold)                & 92 / 89 & 91 / 74 & 77 / 20 \\
Single-step prefetch           & 93 / 92 & 91 / 87 & 86 / 29 \\
Duration horizon, no re-ground & 89 / 88 & 85 / 85 & 87 / 78 \\
\prdur{}                       & 93 / 92 & 91 / 91 & 90 / 81 \\
\oursrow\oursname               & 92 / 91$^\dagger$ & 91 / 90 & 90 / 81$^\dagger$ \\
\midrule
\grouprow{4}{Learned completion detector} \\
Reactive (hold)                & 83 / 78 & 83 / 66 & 73 / 19 \\
\prdur{}                       & 81 / 79 & 80 / 78 & 82 / 69 \\
\oursrow\oursname               & --      & 81 / 79 & 82 / 69 \\
\bottomrule
\end{tabular}
\end{table}

\subsection{Latency costs and scheduling gains}
\label{sec:exp-main}
\textbf{Time tax and error tax.} Holding while the planner thinks multiplies completion time: $1.9\times$ the steps at
3\,s and $5.9\times$ at 20\,s (\cref{fig:results}a). Success@4000 is kept up to 6\,s, but at 20\,s holding can exhaust the
episode budget (75\% vs.\ 86\% at zero latency), and success@1300 collapses to 21\% (three seeds). Continuing the old subgoal instead loses success: 60\% at 3\,s versus 92\% for reactive on the same seed (\cref{tab:sched}).
\textbf{Re-implemented protocols} (\cref{tab:sched}, top). We re-implement only the scheduling of published systems, on
identical components (Astra's released monitor, not its API planner), not complete systems. The official RoboMME protocol
re-queries at every chunk and holds (33\% success@1300 at 3\,s); the asynchronous loop queries at every chunk without holding
and pays the error tax. Astra's schedule holds until the plan arrives and ends subtasks by its monitor; with the same monitor,
prefetching and re-grounding (\prdur{}) add $+16.6$ [$+12.0$, $+21.7$] and $+48.6$ [$+43.1$, $+54.0$]\,pp success@1300 at 6
and 20\,s.

\textbf{Recovery} (three seeds, \cref{fig:results}a). Single-step prefetching recovers 49\% of the waiting time at 3\,s
but only 10\% at 20\,s. The duration horizon without re-grounding recovers 60--63\% at 3--6\,s but loses 7.0\,pp
success@4000 at 6\,s; \prdur{} keeps the recovered time (62\% of the latency-induced completion-time overhead at 6\,s) at equal success@4000.
On the same scenarios (\cref{tab:sched}), \prdl{} raises success@1300 over reactive by $+16.3$ [$+12.0$, $+20.9$]\,pp at
6\,s and $+60.3$ [$+55.1$, $+65.1$] at 20\,s ($\dagger$).

\textbf{Stale coordinates cause the error tax.} Without re-grounding, ButtonUnmaskSwap falls from 70\% to 39\% at 6\,s
(containers are swapped after the plan's coordinates were computed). Changing \emph{only} the coordinates at adoption
restores it to 77\% and moves the success@4000 difference to reactive from $-7.0$ to $0.0$\,pp; a hold-matched control
(\cref{sec:exp-comp}) shows that the refresh, not the pause, does this.

\subsection{How far to plan: knowledge against the deadline}
\label{sec:exp-know}
\begin{table}[t]
\centering
\caption{8B planner with simulator coordinates. Success@4000 / @1300 (\%) with oracle timing; gain in success@1300 over
Reactive (pp, 95\% interval). Oracle timing: 2 seeds; detector: 1 seed. \prsel{}: single-step prefetch at 6\,s, \prdur{} at
20\,s; \prdl{}: 65\,s deadline (with 200\,s its success matches the cap's).}
\label{tab:real}
\footnotesize
\setlength{\tabcolsep}{2.0pt}
\begin{tabular}{lccc}
\toprule
 & @4000 / @1300 & Gain, oracle & Gain, detector \\
\midrule
\latrow{4}{$L = 6$\,s} \\
Reactive     & 56 / 40 & -- & -- \\
\prsel{}     & 59 / 57 & 16.1 [12.6, 19.7] & 10.0 [7.1, 12.9] \\
Plan all     & 61 / 59 & 18.9 [14.3, 23.6] & 15.4 [11.1, 20.0] \\
Cap          & 64 / 55 & 14.4 [11.0, 18.0] & 15.7 [12.0, 19.7] \\
\oursrow\oursname & 65 / 57 & 16.3 [12.7, 19.9] & 18.3 [14.3, 22.6] \\
\midrule
\latrow{4}{$L = 20$\,s} \\
Reactive     & 47 / \phantom{0}8 & -- & -- \\
\prsel{}     & 61 / 50 & 41.7 [36.7, 46.6] & 30.0 [25.7, 34.7] \\
Plan all     & 61 / 50 & 41.6 [36.6, 46.7] & 31.1 [26.6, 36.3] \\
Cap          & 64 / 37 & 29.0 [24.4, 33.9] & 25.4 [21.1, 30.3] \\
\oursrow\oursname & 60 / 49 & 41.0 [36.0, 45.9] & 31.1 [26.3, 36.0] \\
\bottomrule
\end{tabular}
\end{table}
\begin{figure}[t]
\centering
\includegraphics[width=\columnwidth]{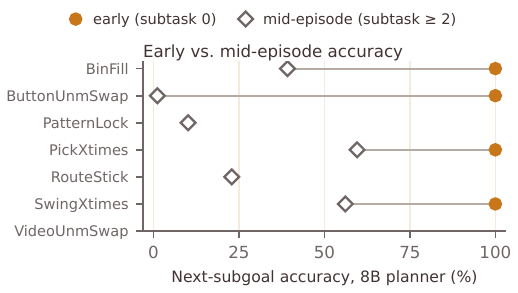}
\caption{Next-subgoal accuracy of the 8B planner for requests issued during subtask 0 (early) or during subtask 2 or later
(oracle timing, test logs of the fixed-horizon runs). PatternLock and RouteStick have no early point because they begin with
demonstration subtasks; all VideoUnmaskSwap requests have index 1. Request counts: \cref{tab:app-req}.}
\label{fig:horizon}
\end{figure}
\textbf{Real planner.} A zero-shot Qwen3-VL-8B planner writes the subgoal text (zero-latency success 56\% vs.\ 86\% with
oracle content, mostly lost on trajectory replay). Planning ahead now has an error source that re-grounding cannot fix: wrong
lookahead \emph{text}, and how often it is wrong depends on when the planner is asked (\cref{fig:horizon}). The
duration-based horizon issues several short requests per episode, many of them mid-episode, and loses 10\,pp success@4000 at
3--6\,s (44 vs.\ 54\% and 46 vs.\ 56\%); \prsel{} (here a single prefetched plan) gains $+16.1$\,pp [$+12.6$, $+19.7$]
success@1300 at 6\,s ($+10.0$ with the detector) and $+2.6$ [$-0.9$, $+6.0$] at 3\,s, level with the cap ($+2.3$). Below we replace the per-latency choice by a single rule
driven by the deployment's deadline.

\begin{table}[t]
\centering
\caption{Success within the deadline (\%) by condition (planner, latency, deadline). Sel.: rule selected per condition on
validation (r reactive, 1/8 fixed horizon, a plan all, c cap). Last row: maximum gap (pp) to the best evaluated rule over
the 11 conditions, including \prdur{} where run (best for 8B, 20\,s, 65\,s: 49.8; Thinking: 11.7).}
\label{tab:gap}
\footnotesize
\setlength{\tabcolsep}{3pt}
\begin{tabular}{lcccc>{\columncolor{prtealbg}}c}
\toprule
Condition & Reactive & Plan all & Cap & Sel. & \oursname \\
\midrule
8B, 6\,s, 65\,s        & 40.4 & 59.3 & 54.9 & 56.6\textsuperscript{1} & 56.7 \\
8B, 6\,s, 200\,s       & 56.3 & 61.0 & 63.7 & 63.7\textsuperscript{c} & 63.6 \\
8B, 20\,s, 65\,s       & \phantom{0}8.1 & 49.7 & 37.1 & 49.1\textsuperscript{8} & 49.1 \\
8B, 20\,s, 200\,s      & 46.6 & 61.1 & 64.0 & 64.0\textsuperscript{c} & 64.0 \\
\addlinespace
$\gamma{=}.95$, 6\,s   & 72.6 & 62.3 & 66.9 & 75.1\textsuperscript{1} & 72.9 \\
$\gamma{=}.85$, 6\,s   & 72.6 & 44.0 & 58.7 & 72.6\textsuperscript{r} & 67.4 \\
$\gamma{=}.70$, 6\,s   & 72.6 & 28.9 & 72.6 & 72.6\textsuperscript{r} & 66.9 \\
$\gamma{=}.95$, 20\,s  & 20.3 & 58.0 & 46.3 & 58.0\textsuperscript{a} & 55.1 \\
$\gamma{=}.85$, 20\,s  & 20.3 & 41.1 & 24.1 & 41.1\textsuperscript{a} & 40.0 \\
$\gamma{=}.70$, 20\,s  & 20.3 & 29.4 & 20.3 & 29.4\textsuperscript{a} & 23.4 \\
\addlinespace
Thinking, 65\,s        & \phantom{0}2.9 & 10.6 & \phantom{0}8.3 & 10.6\textsuperscript{a} & \phantom{0}9.7 \\
\midrule
Max.\ obs.\ gap & 41.7 & 43.6 & 17.1 & 2.7 & 6.0 \\
\bottomrule
\end{tabular}
\end{table}
\textbf{Fixed horizons.} With the real planner, horizons of 2 and 4 lose 13--16\,pp success@4000 at 6\,s, whereas planning everything gains ($+4.7$): it asks
once, early, when the planner is reliable.

\textbf{An absolute cap is not enough.} Capping lookahead at $a(k, j) \ge 0.85$ keeps prefetched text 99\% correct
(planning everything: 80\%) and gives the highest success@4000 of the fixed rules ($+7.4$ [$+4.9$, $+10.1$] and $+17.4$
[$+13.6$, $+21.1$]\,pp over reactive at 6 and 20\,s) but waits where it cannot plan reliably, losing 4.4 and 12.6\,pp
success@1300 to planning everything (caps of 0.5 and 0.7 do not fix both latencies). The synthetic planner (right with
probability $\gamma^d$ at depth $d$) shows both failure modes: at 6\,s, long lookahead can lose more from planning errors than it saves in waiting
time, and at 20\,s the cap trails planning everything by 12--17\,pp.

\textbf{Deadline-aware horizon.} \Cref{eq:know} adds the two references the cap lacks: the accuracy of asking later and whether
waiting fits the deadline. With a 65\,s deadline and the 8B planner it gains $+16.3$ [$+12.7$, $+19.9$]\,pp success@1300 and $+8.6$ [$+5.7$,
$+11.4$] success@4000 at 6\,s, the highest success@4000 of all rules; at 20\,s, where waiting would miss the deadline in 76\%
of decisions, it matches planning everything ($-0.6$\,pp) and gains $+12.0$ [$+8.9$, $+15.4$] over the cap. With a 200\,s deadline,
waiting fits, and it matches the cap's success (identical outcomes on 318--321 of 350 episodes per latency and seed). On the synthetic planner its largest
shortfalls, 5.1 and 5.7\,pp below reactive at 6\,s for $\gamma = 0.85$ and 0.7, come entirely from the 139 of 350 episodes in
which it switched to time-first; there the deadline was borderline (reactive on time in 45\%), and text right 68\% of the time
cost more than the wait it saved ($\gamma = 0.95$: break-even; real planner: $+10$\,pp). The fixed $\tfrac12$ thresholds are
decisive when waiting clearly misses or meets the deadline and cost a few points when it is borderline and lookahead mediocre. Over the 11 conditions of
\cref{tab:gap}, \prdl{}'s largest observed gap to the best rule is 6.0\,pp, against 17.1--43.6\,pp for each fixed rule;
paired, it is not significant in 6 conditions (e.g.\ 8B, 6\,s: 2.6 [$-1.0$, $6.0$]) and significant in four synthetic ones
(up to 6.0 [$2.0$, $10.0$]) and at 8B, 20\,s (0.7 [$0.1$, $1.6$]).

\textbf{Against a rule selected per condition} (\cref{tab:gap}; the last row is a point estimate over 11 conditions that share test scenarios, not a bound). The fair alternative to \cref{eq:know} chooses, for each planner, latency and deadline, the best of reactive, fixed horizons
1, 2, 4 (8B: also 8), planning everything and the cap by success within the deadline on 140 validation episodes,
and locks it (Sel.). On success it is as good or better:
level with \prdl{} on the real planners (8B: within 0.1\,pp; Thinking: $-0.9$ [$-4.0$, $+2.3$] for \prdl{}) and ahead by
1.1--6.0\,pp on the synthetic planner (largest gap to the best rule: 2.7\,pp). The selector reruns all 4--7 candidates (560--980 validation episodes) for every
latency and re-selects for every deadline; \prdl{}'s tables depend on neither ($L$ and $B$ enter \cref{eq:know} at run time).

\textbf{Calibration.} Duration tables from 5 training episodes per task (in \prdur{}) and accuracy tables from 10
validation episodes (in the cap) change success by at most 0.3\,pp at 6 and 20\,s, and duration tables pooled from other
tasks by at most 0.9\,pp, so these components can likely be calibrated with little data; we have not tested \prdl{} itself
under such a budget. Accuracy tables pooled from other tasks lose 6.3 and 8.3\,pp success@4000: what the planner knows is
task-specific.

\textbf{Information revealed later.} PickHighlight, whose targets are highlighted only briefly, is a negative result:
the planner names the right cube in 22--30\% of requests before and after the reveal alike, and no scheduler differs
measurably from reactive.

\subsection{Transfer across deployment conditions}
\label{sec:exp-transfer}
\begin{figure*}[t]
\centering
\includegraphics[width=\textwidth]{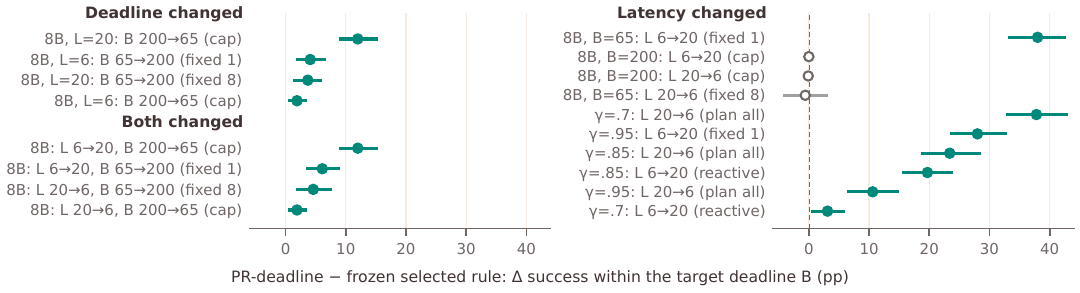}
\caption{Condition transfer. A rule selected on validation for one condition (in parentheses) is frozen and deployed at another
latency $L$ or deadline $B$ (s) of the same planner. $\Delta$: paired difference between \prdl{} and the frozen rule in
success within the target deadline (success@1300 for $B{=}65$\,s, success@4000 for $B{=}200$\,s), 95\% intervals (filled:
excludes zero). Deadline-only transfers compare with keeping the original choice, not with re-selecting for the new deadline.
8B: 2 seeds (fixed 8 at $L{=}6$: 1 seed); $\gamma$: synthetic planner, $B{=}65$\,s, 1 seed.}
\label{fig:transfer}
\end{figure*}
We freeze the selector's choice (the rule, e.g.\ a fixed horizon of 1 or the cap) at a source condition and deploy it at a
target condition of the same planner without new validation. Both it and \prdl{} use the target latency for request timing
(\cref{eq:fire}) and the same duration and accuracy tables; \prdl{} also receives the target deadline. After a latency change
the selector would have to rerun all candidates on validation; after a deadline change alone it could re-score its existing
validation logs for free, so the deadline transfers model a deadline that is unknown or changes after selection,
as when one station serves orders with different due times.

Over the 18 transfers (\cref{fig:transfer}), \prdl{} is significantly ahead of the frozen rule in 15 and never
significantly behind. The pattern follows each rule's premise: a rule chosen for a short latency (reactive, one prefetched
plan) under-covers a long one, planning everything (chosen for a long latency) carries wrong lookahead when waiting is cheap,
and the cap chosen for a generous deadline waits too long for a tight one; transfers in which the same rule stays best are
level. The deadline-only transfers show that \prdl{} improves on keeping the original choice, not on a selector that
re-scores its validation logs for the new deadline. Within a condition, the selector's advantage (up to 6\,pp, synthetic) is
smaller than what a frozen choice loses across conditions (up to 38\,pp after a latency change, 12\,pp after a deadline
change).

\subsection{Mechanisms: horizon and re-grounding}
\label{sec:exp-comp}
With oracle plan content (\cref{tab:sched}), one prefetched subgoal recovers most of the success@1300 gain at
6\,s but little at 20\,s ($+8.3$\,pp), whereas 8 subgoals or planning everything reach $+60$: the horizon must cover the
latency. \emph{Re-grounding} adds $+4.6$, $+6.0$ and $+3.7$\,pp success@4000 at 3/6/20\,s (all intervals exclude zero). A
hold-matched control that pauses for the same 0.3\,s without refreshing separates the refresh from the pause
(\cref{fig:results}b): the refresh helps where cached plans are stale. At 6\,s, where 32\% of ButtonUnmaskSwap plans are stale at adoption, the
pause alone changes success@4000 by $+1.1$ [$-1.4$, $+3.7$]\,pp and the refresh adds $+4.9$ [$+2.3$, $+7.4$] (ButtonUnmaskSwap
52\%$\to$90\%). At 20\,s, where only 1\% are stale, the refresh adds $+0.0$ and the $+3.7$ [$+0.9$, $+6.9$]\,pp of the
re-grounding hold come from the pause itself (ButtonUnmaskSwap: 8 episodes gained, 1 lost), an effect unrelated to grounding
that we do not claim. With Gaussian grounding noise of 10 or 20\,px per axis (our 8B grounder: 12.5\,px median), re-grounding adds $+3.2$
[$-0.6$, $+7.2$] and $+2.0$ [$-2.6$, $+6.6$]\,pp at 6\,s: with noisy grounding, the estimated gains are smaller and their
confidence intervals include zero. Requesting at subtask start instead of by \cref{eq:fire} changes success by ${\le}0.6$\,pp.

\subsection{Replacing oracle components}
\label{sec:exp-real}
\label{sec:exp-oracle}

\begin{figure}[t]
\centering
\includegraphics[width=\columnwidth]{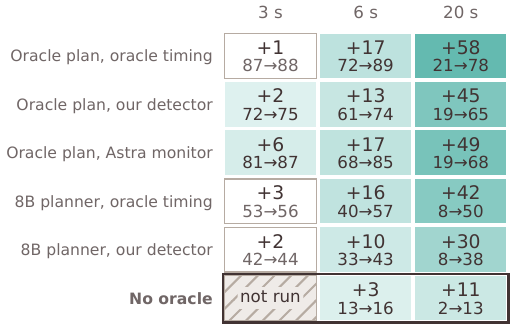}
\caption{Oracles replaced by real components: paired $\Delta$success@1300 (pp) to reactive and, below, reactive$\to$PR
success@1300 (\%), where PR is \prdur{} with the oracle plan and \prsel{} with the 8B planner. Seeds: 3 for the oracle plan
with oracle timing or our detector, 2 for the 8B planner, 1 otherwise. Filled: 95\% interval excludes zero; hatched: not run.}
\label{fig:oracle}
\end{figure}

The real planner was treated in \cref{sec:exp-know}; here we replace the remaining oracles (\cref{fig:oracle}).
\textbf{Real grounding.} With a zero-shot Qwen3-VL-8B grounder supplying all coordinates (re-grounding hold 0.7\,s; median error 12.5\,px), zero-latency success is 51\% against 90\% with simulator
coordinates (the VLA was trained on exact ones). The gain of \prdur{} persists: $+8.9$\,pp [$+4.9$, $+12.9$]
success@1300 at 6\,s and $+24.6$ at 20\,s.
Re-grounding cuts the error on moved targets (37.5 to 12.1\,px) but adds noise on static ones (8.5 to 13.9\,px).

\textbf{Completion signals} (\cref{fig:oracle}). Our detector loses 7--14\,pp to oracle timing, mostly on SwingXtimes,
where any overshoot counts as an extra swing; as a component comparison, the Astra-on-RoboMME monitor~\cite{astra2026} (fine-tuned Qwen3-VL-4B, every
16 steps) is better only there (pooled 83.8\% vs.\ 80.8\%; oracle 89.2\%), and a hybrid matches it (83.4\%) with 3 instead of 19
calls per episode. The gain persists with every signal: with the detector, \prdl{} exceeds reactive in success@1300 by $+12.9$ [$+8.6$, $+17.1$]
and $+49.4$ [$+44.3$, $+54.6$]\,pp at 6 and 20\,s (\prdur{}: similar on all three seeds). With no oracle at all (8B planner and grounder, detector) absolute success is low, but the gain remains: 2\% to 13\% success@1300 at 20\,s ($+11.1$\,pp
[$+8.0$, $+14.6$]; $+5.7$ [$+2.9$, $+8.6$] at 4000) and $+3.4$\,pp [$+1.1$, $+6.0$] at 6\,s.

\subsection{Evaluation with measured computation costs}
\label{sec:exp-ledger}
\begin{table}[t]
\centering
\caption{All components learned (8B planner and grounder, learned detector); measured computation is charged as simulated
time, in simulation. Success@1300 (\%) and the paired gain of \prdl{} (65\,s deadline) over Reactive (pp, 95\% interval);
1 seed. Call: median request including grounding.}
\label{tab:ledger}
\footnotesize
\setlength{\tabcolsep}{4pt}
\begin{tabular}{lcc}
\toprule
 & 8B local (\lat{1.4\,s}/call) & 8B-Thinking (\lat{17.6\,s}/call) \\
\midrule
Reactive          & 17.4 & \phantom{0}2.9 \\
\prdur{}          & 14.6 & 11.7 \\
\oursrow\oursname  & 18.6 & \phantom{0}9.7 \\
\midrule
\oursrow Gain, \prdl{}     & $+1.1$ & $+6.9$ \\
\oursrow                  & [$-1.7$, $+4.0$] & [$+4.0$, $+9.7$] \\
\bottomrule
\end{tabular}
\end{table}
Here planner and grounder calls arrive after their measured duration, and re-grounding and VLA inference hold the robot.
Qwen3-VL-8B-Thinking thinks for at most 1024 tokens (uncapped: 64--129\,s) and has its own accuracy tables; the local call
(1.4\,s, not 0.38\,s) includes grounding and shares its GPU with six episodes. Latency estimates (1, 15\,s) were fixed before
testing.

With the local planner, waiting is only 9.1\% of reactive episode time; \prdl{} halves it, but re-grounding with the real grounder costs 1.9\%, and success does not change significantly (\prdur{}: $-2.9$ [$-6.0$, $+0.3$]). With the reasoning planner, waiting dominates (61\%); \prdl{} cuts it to 45\% and raises success@1300 from 2.9 to 9.7\%
(success@4000 $+4.6$ [$+0.9$, $+8.3$]\,pp), within 2\,pp of the duration-based horizon and of planning everything; the cap
gains $+5.4$. The cross-model comparison does not isolate latency, and planner choice is a separate trade-off: the fast planner
with reactive scheduling still reaches higher success@1300 (17.4\%).

\subsection{Applicability and deployment cost}
\label{sec:exp-deploy}
\textbf{What it saves} (\prdl{}; an estimate from the simulated episodes, assuming each attempt ends at success, failure or
the 65\,s deadline and the next starts with zero reset time; full table in Appendix~\ref{app:deploy}). On-time tasks per hour rise
$1.9\times$ and $4.6\times$ at 6 and 20\,s with oracle content and $6.6\times$ with the 8B planner at 20\,s, but change by
only $0.98$--$1.09\times$ at 0.3--1\,s; planner calls per attempt fall by 32--58\% (fewer, longer requests), and with the
reasoning planner ($3.5\times$) tokens per attempt by 31\%. With oracle content, \prdl{} at
20\,s matches the on-time success of reactive at 4.4\,s, so a planner can be about $4\times$ slower (cheaper hardware, remote
serving, more robots per planner server) at equal on-time success. \textbf{When it applies.} (i) \emph{Latency}: waiting
must be a substantial share of task time; with 1--3\,s subtasks the gain is clear from 3\,s on, while at 0.3--1\,s and with the
1.4\,s local planner success@1300 does not change significantly, since the re-grounding hold is of the order of the latency it
hides. (ii) \emph{Knowable lookahead}: planning ahead pays where the
planner knows the next steps at least as well as it would later or, when waiting would miss the deadline, where a
lookahead subgoal is more likely right than wrong or at least as accurate as asking later (\cref{eq:know});
otherwise \cref{eq:know} stops prefetching (within 6\,pp of reactive in our synthetic conditions); PickHighlight remains
perception-limited even after target revelation. (iii) \emph{Re-grounding} pays where plans go
stale while cached; with noisy grounding its gain is uncertain. (iv) \emph{Calibration}: per-task tables, estimated once per
planner. \textbf{Where it fits} (an extrapolation): plans that follow from the instruction with a slow or variable planner, as in
kitting from a list, recipe-driven assembly or counting tasks served by a remote planner shared across robots; conditionally
on grounding, scenes that change while plans wait; not fast on-board planners or search and inspection.

\subsection{Robustness}
\label{sec:exp-robust}
\textbf{Latency jitter.} With log-normal latency ($\sigma{=}0.5$, same median) and the scheduler planning for the median,
\prdl{} (oracle text) gains $+20.9$ [$+15.7$, $+26.3$] and $+41.4$ [$+36.3$, $+46.6$]\,pp success@1300 at 6
and 20\,s; success@4000 changes by $-0.3$ [$-2.9$, $+2.6$] and $+17.7$\,pp.

\textbf{Real-robot subtask timing.} Offline, we use \num{26170} teleoperated dual-arm episodes from AgiBot
World~\cite{agibot2025} (29 tasks, per-frame subtask labels). Real subtasks are longer (median 7.1\,s); replaying \cref{eq:fire} on \num{24637}
held-out boundaries, reactive waiting adds 23/47/155\% to episode duration at 3/6/20\,s and a single prefetched plan
0.6/5.3/94\%. Retrained on these data, our detector reaches AUC 0.97 on seen tasks but misses 50\% on held-out ones.

\section{Conclusion}
\label{sec:limits}
When a slow planner drives a fast VLA, waiting for each plan, continuing a finished subgoal and adopting plans with stale
coordinates are separate costs. In controlled simulation they call for three scheduling decisions: when to request, how far
ahead to plan, and how to adopt a cached plan. With oracle plan content, prefetching and re-grounding recover much of the
latency-induced completion-time overhead, with comparable or higher success in the evaluated settings, and a hold-matched
control attributes the success gain of re-grounding to refreshed coordinates where cached plans are stale. With a real
planner, how far to plan trades what it knows now against what it would know later and what waiting costs; making that
trade-off explicit matches a per-condition validation-selected rule without that search, and holds up when latency
or deadline change while a frozen selected rule does not.

The benefit requires planner latency that is long relative to subtasks and lookahead the planner can know; no statistically
significant improvement was observed with a 1.4\,s local planner, and if latency and deadline are fixed and known, a rule
validated for them is an equal or better choice. All closed-loop experiments are in simulation, on one benchmark and one VLA (real-robot data only offline);
absolute success with fully learned components is low; published systems enter only through re-implemented protocols and
components, and unified reasoning-action models~\cite{ora2026,pi1} are not evaluated; latency is mostly injected, and StopCube is excluded. The horizon needs task-specific accuracy tables (small
tables were tested only with simpler variants), and its fixed thresholds can cost up to 6\,pp when the deadline is
borderline. The throughput figures of \cref{sec:exp-deploy} assume zero reset time, and the application scenarios named there
are conditional extrapolations. Open problems are lookahead as accurate as the next step and completion signals that see
targets.

\bibliographystyle{IEEEtran}
\bibliography{refs}
\clearpage
\appendices

\section{Seeds and sample sizes}
\label{app:seeds}
All closed-loop results use the official RoboMME test split, 7 tasks $\times$ 50 episodes $=$ 350 scenarios per VLA seed.
VLA seeds are the sampling seeds of the $\pi_{0.5}$-based policy (42, 7 and 123). Validation-based choices (selector, accuracy
tables, detector tuning) use the validation split only. \Cref{tab:app-seeds} lists the seeds behind each result.

\begin{table*}[t]
\centering
\caption{VLA seeds and paired samples per result.}
\label{tab:app-seeds}
\footnotesize
\setlength{\tabcolsep}{3pt}
\rowcolors{2}{}{groupbg}
\begin{tabular}{lll}
\toprule
Result & Seeds & Pairs per cell \\
\midrule
\Cref{fig:results}(a), latency sweep & 42, 7, 123 & 1050 \\
\Cref{fig:results}(b), hold-matched control & 42 & 350 \\
\Cref{tab:sched}, all rows & 42 & 350 \\
\Cref{tab:real}, oracle timing & 42, 7 & 700 \\
\Cref{tab:real}, learned detector & 42 & 350 \\
\Cref{tab:gap}, 8B rows & 42, 7 & 700 \\
\Cref{tab:gap}, synthetic and Thinking rows & 42 & 350 \\
\Cref{tab:gap}, selector validation & 42 (validation) & 140 per candidate \\
\Cref{fig:horizon} & 42 & \cref{tab:app-req} \\
\Cref{fig:transfer}, 8B transfers & 42, 7 (fixed 8 at 6\,s: 42) & 700 (350) \\
\Cref{fig:transfer}, synthetic transfers & 42 & 350 \\
\Cref{fig:oracle}, oracle plan, oracle timing or detector & 42, 7, 123 & 1050 \\
\Cref{fig:oracle}, 8B planner rows & 42, 7 & 700 \\
\Cref{fig:oracle}, Astra monitor, no-oracle rows & 42 & 350 \\
\Cref{tab:ledger}, measured computation & 42 & 350 \\
Robustness, real grounding, grounding noise & 42 & 350 \\
Calibration tables & 42 (cap: 42, 7) & 350 (700) \\
\bottomrule
\end{tabular}
\end{table*}

\section{Variants and run switches}
\label{app:switches}
Every run is one call of our runner per task and configuration (paths to tables omitted, \cref{tab:app-switches}). All
variants hold the robot while no plan is available unless stated.

\begin{table*}[t]
\centering
\caption{Run switches per variant.}
\label{tab:app-switches}
\footnotesize
\rowcolors{2}{}{groupbg}
\begin{tabular}{lp{13.2cm}}
\toprule
Variant & Switches \\
\midrule
Reactive & (none) \\
Continue old subgoal & \texttt{--wait continue} \\
Single-step prefetch & \texttt{--prefetch lookup --prefetch-horizon 1 --reground-s 0.3} \\
Duration horizon, no re-ground & \texttt{--prefetch lookup --prefetch-horizon adaptive --extra-s-per-subgoal 0.3} \\
\prdur{} & as above \texttt{+ --reground-s 0.3} \\
Hold-only control & \prdur{} \texttt{+ --reground-hold-only} \\
Plan all & \texttt{--prefetch lookup --prefetch-horizon 16 --extra-s-per-subgoal 0.3 --reground-s 0.3} \\
Cap ($\tau{=}0.85$) & plan all \texttt{+ --acc-table <a> --acc-tau 0.85} \\
\oursrow\oursname & plan all \texttt{+ --acc-table <a> --now-table <a\_now> --n-table <K> --deadline-s 65|200} \\
Learned detector & \texttt{--detector <model> --det-theta 0.9 --det-consec 2 --det-watchdog lookup --det-suspect-hold} \\
Astra monitor & \texttt{--monitor-port-base <port>} (released Astra-on-RoboMME monitor) \\
8B planner / grounder & \texttt{--planner vlm} / \texttt{--grounder vlm} \\
Synthetic planner & \texttt{--planner synth --synth-decay} $\gamma$ \\
Measured computation & \texttt{--ledger} (latency estimates 1\,s and 15\,s for the local and Thinking planners) \\
\bottomrule
\end{tabular}
\end{table*}

\section{Parameters}
\label{app:params}
Control at 20\,Hz with 16-action chunks; episode cap 4000 steps (200\,s); deadline 1300 steps (65\,s) unless stated.
Latency $L \in \{0.3, 1, 3, 6, 20\}$\,s; each extra subgoal in one request adds 0.3\,s. Request trigger: \cref{eq:fire} with
the 10th percentile of each task's subtask duration from 100 zero-latency training rollouts. Re-grounding hold 0.3\,s
(0.7\,s with the 8B grounder). \Cref{eq:know}: both thresholds $\tfrac12$; accuracy tables for stages $k = 0, 1, {\ge}2$
from validation runs; $K$ is the median number of subtasks per task in training. Cap $\tau = 0.85$. Synthetic planner:
correct with probability $\gamma^d$ at depth $d$, $\gamma \in \{0.95, 0.85, 0.70\}$. Grounding noise: Gaussian,
$\sigma \in \{10, 20\}$\,px per axis. Latency jitter: log-normal, $\sigma = 0.5$, same median. Thinking planner: at most
1024 thinking tokens.

\section{Hardware, concurrency and determinism}
\label{app:hardware}
Simulation and VLA inference ran on 8$\times$RTX~5090 and 2$\times$A800 containers with two to four workers per GPU, each
worker with its own VLA server. Each task is assigned to one GPU type for all compared configurations (PickXtimes and
SwingXtimes on A800, the others on RTX~5090 for oracle-content runs; real-planner runs on A800), so pairs never mix GPU
types. The 8B planner, grounder and Thinking planner are served by vLLM on an A800. XLA runs with deterministic kernels and
autotuning disabled, and each episode runs in a forked process; re-running an episode reproduces it step by step (300/300
checked episodes), including the replayed episode of \cref{fig:teaser}.

\section{Completion detector}
\label{app:detector}
Features: joint state and its changes, gripper, previous action, elapsed time, task and subgoal template (0.3\,ms per
check). Training: delayed-switch traces in which the old subgoal keeps running for 0--48 steps after completion, 40 training
and 20 validation episodes per task. Online: it scores every 4 steps and fires after two consecutive scores $\ge 0.9$,
counting elapsed time from plan adoption; it forces completion after $1.5\,q_{90}(d_k){+}50$ steps (watchdog) and holds the
robot after a first above-threshold score (suspect-hold), both selected on validation. On 446 validation boundaries: AUC
0.996, early fires 1.3\%, misses 2.0\%.

\section{Requests behind Fig.~\ref{fig:horizon}}
\label{app:requests}
\Cref{tab:app-req} reports the request counts underlying \cref{fig:horizon}.
\begin{table}[h]
\centering
\caption{Next-subgoal requests per task and stage (8B planner, oracle timing).}
\label{tab:app-req}
\footnotesize
\rowcolors{2}{}{groupbg}
\begin{tabular}{lrr}
\toprule
Task & Subtask 0 & Subtask ${\ge}2$ \\
\midrule
BinFill & 400 & 436 \\
ButtonUnmaskSwap & 400 & 86 \\
PatternLock & -- & 344 \\
PickXtimes & 400 & 361 \\
RouteStick & -- & 441 \\
SwingXtimes & 400 & 458 \\
VideoUnmaskSwap & \multicolumn{2}{c}{184 requests, all at index 1} \\
\bottomrule
\end{tabular}
\end{table}

\section{Deployment estimate}
\label{app:deploy}
Derived from the simulated episodes, not a measured station: each attempt ends at success, at the simulator's failure or at
the 65\,s deadline, and the next starts with zero reset time. On-time tasks per hour $= 3600 \cdot$ success@1300 / mean
attempt time (s); calls are planner requests per attempt; ratios are point estimates without intervals (\cref{tab:app-deploy}).
With the reasoning planner, tokens per attempt fall from 3756 to 2594 ($-31\%$). With oracle content, \prdl{} at 20\,s
matches the on-time success of Reactive at 4.4\,s (log-linear interpolation of Reactive over latency).

\begin{table}[h]
\centering
\caption{Deployment estimate: \prdl{} (65\,s deadline) against Reactive.}
\label{tab:app-deploy}
\footnotesize
\setlength{\tabcolsep}{2.5pt}
\begin{tabular}{llr>{\columncolor{prtealbg}}crr>{\columncolor{prtealbg}}c}
\toprule
 & & \multicolumn{2}{c}{Tasks/h} & & \multicolumn{2}{c}{Calls} \\
\cmidrule(lr){3-4}\cmidrule(lr){6-7}
Setting & \lat{$L$} & React. & \oursname & Ratio & React. & \oursname \\
\midrule
Oracle content & \lat{0.3\,s} & 161 & 158 & 0.98 & 4.5 & 1.9 \\
 & \lat{1\,s} & 144 & 156 & 1.09 & 4.5 & 1.9 \\
 & \lat{3\,s} & 105 & 148 & 1.41 & 4.5 & 1.9 \\
 & \lat{6\,s} & 65 & 123 & 1.89 & 4.5 & 1.9 \\
 & \lat{20\,s} & 12 & 57 & 4.62 & 4.4 & 1.9 \\
\midrule
8B planner & \lat{6\,s} & 37.3 & 67.1 & 1.80 & 3.8 & 2.6 \\
 & \lat{20\,s} & 5.6 & 37.0 & 6.65 & 3.7 & 1.8 \\
\midrule
Measured & \lat{1.4\,s} & 18.8 & 20.7 & 1.10 & 3.9 & 3.3 \\
 & \lat{17.6\,s} & 2.0 & 7.1 & 3.53 & 3.9 & 2.5 \\
\bottomrule
\end{tabular}
\end{table}
Oracle content: 1 seed; 8B planner: 2 seeds; measured computation (8B local 1.4\,s, 8B-Thinking 17.6\,s): 1 seed.

\end{document}